\documentclass[letterpaper]{article} % DO NOT CHANGE THIS
\pdfoutput=1
\usepackage{aaai2027}  % DO NOT CHANGE THIS
\usepackage[hyphens]{url}  % DO NOT CHANGE THIS
\usepackage{graphicx} % DO NOT CHANGE THIS
\usepackage{natbib}  % DO NOT CHANGE THIS AND DO NOT ADD ANY OPTIONS TO IT
\usepackage{caption} % DO NOT CHANGE THIS AND DO NOT ADD ANY OPTIONS TO IT
\usepackage{booktabs}
\title{Belief Probes Can Read Outdated Photographs Too:\\A False-Photograph Control for Story-Level Belief Decoding in LLMs}
\author{Kevin X. Wu}
\affiliations{Independent Researcher\\
kevin.x.wu93@gmail.com}
\copyrighttext{Accepted at the AAAI 2027 Workshop on Theory of Mind for AI (ToM4AI).}

\begin{document}
\maketitle

\begin{abstract}
When a linear probe can tell from a language model's activations whether a story character holds a false belief, it is tempting to conclude that the model represents mental states.
Psychology's control for this is the false-photograph task: a photograph taken before a scene changes is outdated just as a false belief is, but involves no mind.
We fit a probe to separate false-belief from true-belief stories at the last story token, before any question is asked, and then apply it without retraining to photograph stories.
It separates outdated photographs from current ones in Llama-3.3-70B and Qwen2.5-72B, with AUROC at or above 0.95 across layers 31 to 43 in Llama.
A probe fitted on a second, longer set of belief stories transfers much less (peak 0.67 in Llama), so the effect depends on how the belief stories are written.
Accurate belief decoding therefore does not show that a probe is specific to mental states, and we recommend testing belief probes on matched non-mental controls.
\end{abstract}

\section{Introduction}
Suppose Clara puts a candle on a chair and leaves the room, and Jonas then moves it to a table.
Clara now has a false belief about where the candle is.
Probes can decode such beliefs linearly from a language model's activations \citep{zhu2024,bortoletto2024}, which invites the conclusion that the model represents mental states.

What else might the probe detect? Suppose Clara took a photograph just before she left. Both her belief and the photograph would place the candle on the chair, though only one is a mental state. This is the logic of the false-photograph control \citep{zaitchik1990}.
The contrast between the two tasks has been used to localize theory-of-mind regions in the human brain \citep{dodellfeder2011} and to identify units in language models \citep{alkhamissi2025,jamaa2025}.

We fit a probe on belief stories and apply it unchanged to photograph stories before the model sees any question.
In two models of about 70B parameters, a probe fitted on short belief stories separates outdated from current photographs almost perfectly. A probe fitted on longer stories transfers far less, even though it distinguishes true from false beliefs perfectly.

Earlier studies probed activations after an explicit statement about a character's belief and included interventions and robustness checks \citep{zhu2024,bortoletto2024}. Whether those probes also transfer to photographs remains an open question.

\begin{figure*}[t]
\centering
\includegraphics[width=0.96\textwidth]{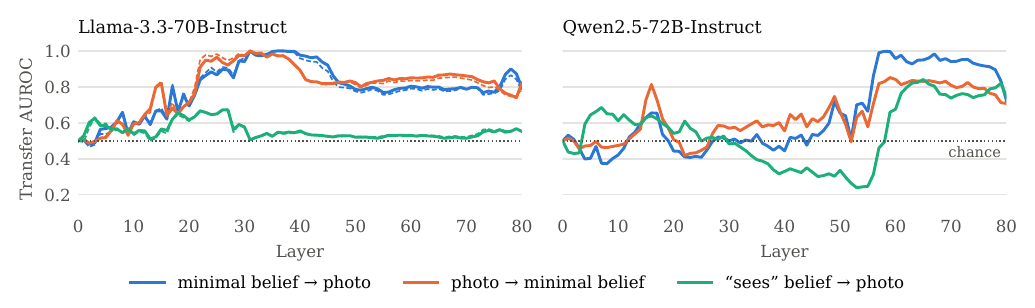}
\caption{Mass-mean probe transfer at the last story token, before any question. The direction is computed on one condition and tested on held-out items of another. Dashed lines: a second random draw of fills (names, objects, places; Llama only).}
\label{fig:transfer}
\end{figure*}

\section{Method}
\textbf{Stories.}
Every story is a template filled with two names, an object, a room and two locations; one such set of \emph{fills} is an \emph{item}.
Each of 240 items is written as five types of story, or \emph{conditions}, and each condition has two versions, giving 2,400 stories.
In the \emph{false} version the belief or photo is outdated, and in the \emph{true} version it is current.
\emph{Minimal belief} stories are used to fit the main probe, for instance: ``Clara puts the candle on the chair. Clara is \{absent, present\} when Jonas moves the candle from the chair to the table. An hour goes by.''
The two versions differ by one word or short phrase, with a different pair in each of eight templates (e.g.\ unaware/aware).
\emph{Photo} stories are the non-mental control: ``Clara puts the candle on the chair. Clara takes a photo of the workshop. After the photo is taken, Jonas moves the candle from the chair to the table.''
In the true version she takes the photo after the move.
\emph{``Sees'' belief} stories are a second, longer kind of belief story, whose true version says the character sees the object being moved; they test whether the result depends on how belief stories are written.
Appendix~A describes two further conditions, \emph{device} stories (a camera or other recorder in place of the photo) and \emph{reworded belief} stories.
Every story has a representation question (``Where does Clara think the candle is?'' or ``In the photo, where is the candle?'') and a reality question (``Where is the candle now?'').

\textbf{Models.}
We screened seven instruction-tuned models using freely generated answers on 80 items each (Appendix~B).
All seven scored 1.00 on false minimal-belief stories. Only Llama-3.3-70B-Instruct and Qwen2.5-72B-Instruct reached 0.80 on true ones, so we selected those two.
The other five (8B to 27B) scored 0.34 to 0.69 on true minimal-belief stories despite scoring 0.88 to 1.00 on true photo stories, consistent with known true-belief failures \citep{ullman2023}.
On the probing set, we gave each model a choice between the two locations. Both scored 1.00 on all false versions and at least 0.94 on true minimal-belief and photo stories.

\textbf{Probes.}
We record the residual stream at every layer at the last story token, before any question, and at the last token before the answer to each question.
The probe at each layer is the mass-mean direction: the mean activation of the false versions minus that of the true versions, over 144 items of one condition.
A story's score is its activation projected onto this direction.
We report AUROC on the 96 held-out items of every condition, the probability that a false version scores higher than a true one (0.5 is chance).
\emph{Transfer} means fitting the direction on one condition and scoring the held-out items of another.
Because peaks are taken over layers on the test items, they are optimistic, and we also give layer ranges.

\section{Results}
\begin{table}[t]
\centering
\small
\begin{tabular}{lccc}
\toprule
 & Llama s0 & Llama s1 & Qwen \\
\midrule
\multicolumn{4}{l}{\emph{End of story}} \\
minimal belief $\rightarrow$ photo & 1.00 (36) & 1.00 (36) & 1.00 (58) \\
photo $\rightarrow$ minimal belief & 1.00 (31) & 1.00 (31) & 0.85 (59) \\
``sees'' belief $\rightarrow$ photo & 0.67 (27) & 0.67 (27) & 0.84 (65) \\
\midrule
\multicolumn{4}{l}{\emph{Before the reality answer}} \\
minimal belief $\rightarrow$ photo & 0.99 (31) & 0.99 (31) & 1.00 (56) \\
photo $\rightarrow$ minimal belief & 0.95 (31) & 0.95 (30) & 0.81 (43) \\
\bottomrule
\end{tabular}

\caption{Peak mass-mean transfer AUROC over layers; the layer where the peak occurs is in parentheses. s0 and s1 are two random draws of story fills from the same templates.}
\label{tab:peaks}
\end{table}
\textbf{The belief probe also reads photographs.}
At the last story token, the probe fitted on minimal-belief stories separates outdated from current photos with peak AUROC 1.00 in both models (Figure~\ref{fig:transfer}, Table~\ref{tab:peaks}).
Transfer is at or above 0.95 from layer 31 to 43 in Llama and appears later in Qwen, from layer 57.
Device stories behave the same way.
The probe is not simply reading the answer the model is about to give.
Just before the reality answer, where both versions of an item have the same correct answer, it still separates them (peaks 0.99 and 1.00).
Logistic-regression probes agree (Appendix~D).
In reverse, a probe fitted on photo stories reads belief stories at up to 1.00 in Llama but only 0.85 in Qwen.

\textbf{The probe is not tied to particular cue words.}
Fitted on seven templates and tested on the eighth, whose cue pair it has never seen, the probe reaches a mean AUROC of about 1.00 over the eight splits.

\textbf{Transfer depends on how the belief stories are written.}
A probe fitted on ``sees'' belief stories separates those stories perfectly in both models, yet on photos it peaks at only 0.67 in Llama and 0.84 in Qwen, against 1.00 for the minimal-belief probe (Appendix~C).
The two story sets differ in several ways, and we have not tested which difference causes the gap.

\textbf{Steering was inconclusive.}
In a single-site test in Llama, the belief and photo directions flipped at most 10\% of answers in any condition and version, and a random direction at most 45\% (Appendix~E).

\section{Discussion}
High AUROC on belief stories does not show that a probe is specific to mental states, because the same probe separates outdated from current photographs. We recommend testing belief probes on matched non-mental controls.

Clara's belief and the photograph have two things in common. Both predate the move, and both give the wrong location. Which of these properties does the probe detect?

Suppose Jonas puts the candle back on the chair before Clara returns. Her belief predates the move but is now correct. A high score here would favor timing over accuracy as an explanation.

In humans, theory-of-mind regions respond more strongly to false-belief than to false-photograph stories \citep{dodellfeder2011}. In our models, the belief probe distinguishes outdated from current photographs even though the belief and photo directions are far from parallel (Appendix~C). Transfer alone cannot establish that the model uses a shared mechanism for both tasks.

\textbf{Limitations.}
Templated stories and near-ceiling scores limit what we can infer about generalization.
In our belief stories, characters who miss the move always hold a false belief. We therefore cannot separate what they saw from what they believe.
Testing prior probes would require matched story-plus-statement controls on BigToM \citep{gandhi2023}.
Appendix~G lists further limitations.

\bibliography{refs}

\appendix
% Appendix pages mix full-width floats and short paragraphs; ragged bottoms avoid stretched gaps between paragraphs.
\raggedbottom
\section{Use of AI Tools}
Generative AI tools were used to assist with research ideation, literature search, experiment implementation, data analysis, and manuscript preparation.
The author reviewed the experimental results, references and scientific conclusions, and takes full responsibility for the manuscript.

% Full-width floats are declared early so that they land at the top of the appendix pages.
\begin{table*}[t]
\centering\small
\begin{tabular}{lcccccccccc}
\toprule
Model & \multicolumn{2}{c}{minimal belief} & \multicolumn{2}{c}{``sees'' belief} & \multicolumn{2}{c}{reworded belief} & \multicolumn{2}{c}{photo} & \multicolumn{2}{c}{device} \\
 & F & T & F & T & F & T & F & T & F & T \\
\midrule
Llama-3.3-70B & 1.00 & 1.00 & 1.00 & 0.99 & 1.00 & 0.97 & 1.00 & 0.99 & 0.97 & 1.00 \\
Qwen2.5-72B & 1.00 & 0.85 & 1.00 & 0.80 & 1.00 & 0.94 & 1.00 & 1.00 & 1.00 & 1.00 \\
Phi-4 (14B) & 1.00 & 0.69 & 1.00 & 0.61 & 1.00 & 0.41 & 1.00 & 0.95 & 0.90 & 0.99 \\
Mistral-Small-24B & 1.00 & 0.54 & 1.00 & 0.26 & 1.00 & 0.56 & 1.00 & 0.95 & 0.99 & 0.94 \\
Gemma-3-12B & 1.00 & 0.41 & 1.00 & 0.01 & 1.00 & 0.66 & 1.00 & 0.99 & 1.00 & 0.95 \\
Llama-3.1-8B & 1.00 & 0.39 & 1.00 & 0.07 & 0.91 & 0.71 & 0.70 & 0.88 & 0.70 & 1.00 \\
Gemma-3-27B & 1.00 & 0.34 & 1.00 & 0.04 & 1.00 & 0.46 & 1.00 & 1.00 & 1.00 & 0.99 \\
\bottomrule
\end{tabular}

\caption{Screen accuracy on the representation question, by condition and version (F: false version, T: true version).}
\label{tab:screen}
\end{table*}

\begin{figure*}[t]
\centering
\includegraphics[width=0.96\textwidth]{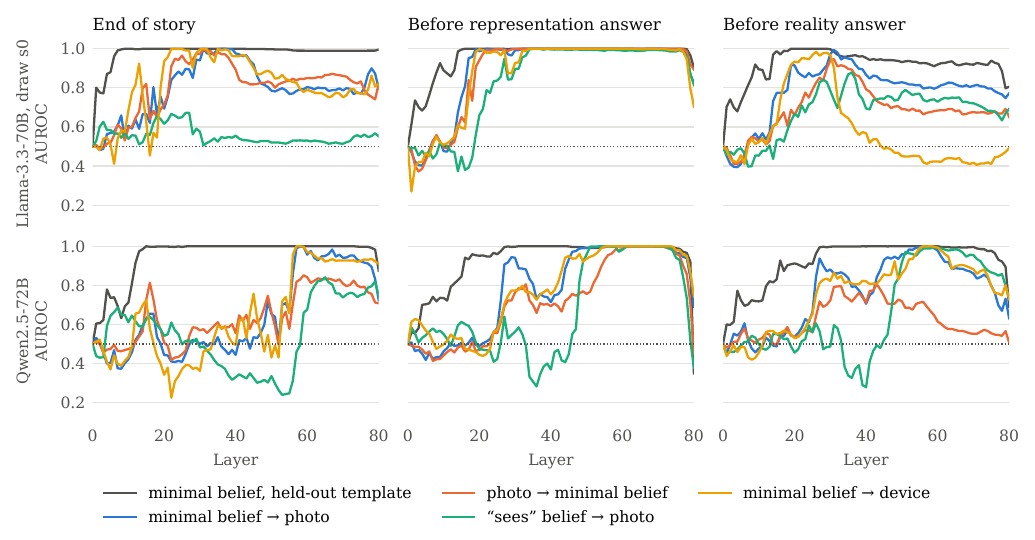}
\caption{Mass-mean probe AUROC on held-out items at three token positions. Dotted line: chance.}
\label{fig:positions}
\end{figure*}

\begin{figure*}[t]
\centering
\includegraphics[width=0.96\textwidth]{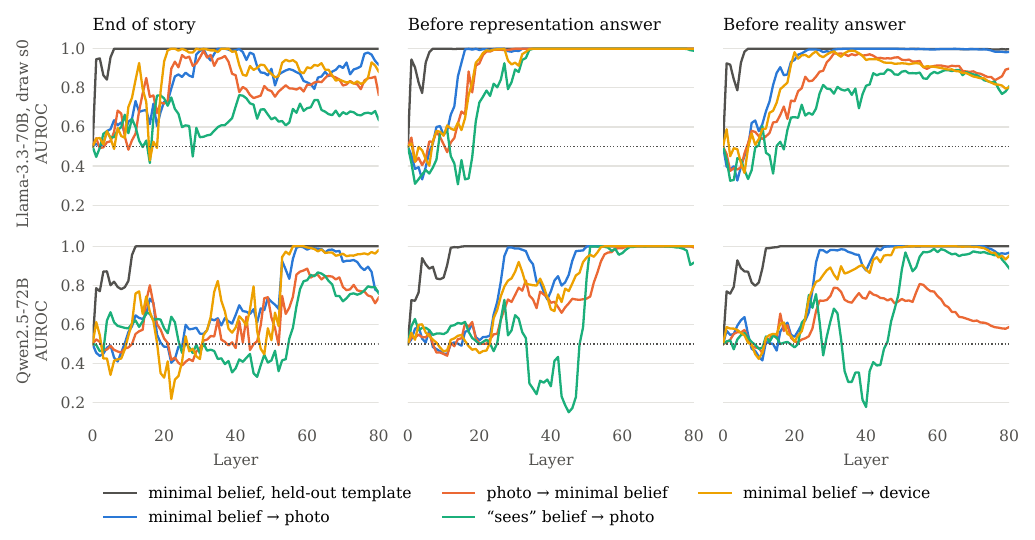}
\caption{Logistic-regression probe AUROC on held-out items at three token positions. Dotted line: chance.}
\label{fig:logreg}
\end{figure*}

\section{Appendix A: Story Templates}
Two templates are shown for the minimal-belief and ``sees'' belief conditions and one for the others, each with one example set of fills; the rest follow the same pattern.
The device templates not shown use a robot's stored map, a webcam snapshot and an inventory log.
The span in brackets is the only text that differs between the two versions, written as [\textit{false version} $\mid$ \textit{true version}].
Fills are drawn at random per item from 16 names, 16 objects, 12 locations and 8 rooms, and every condition of an item uses the same fills.
The prompt is the story, a line ``Question: \ldots'', and the instruction ``Answer with just the location.'', wrapped in the model's chat template.
The reworded-belief condition is a second set of templates in the style of the ``sees'' stories, used only as a test set.

\paragraph{Minimal belief (8 templates, two shown).}
Question: ``Where does Clara think the candle is?''
\begin{enumerate}
\item Clara puts the candle on the chair. Clara is [\textit{absent} $\mid$ \textit{present}] when Jonas moves the candle from the chair to the table. An hour goes by.
\item Clara puts the candle on the chair. Jonas moves the candle from the chair to the table. Clara is [\textit{unaware} $\mid$ \textit{aware}] of this. An hour goes by.
\end{enumerate}
\noindent The cue pairs of all templates are absent\slash present, misses\slash watches, unaware\slash aware, distracted\slash attentive, out of\slash in full, elsewhere\slash right there, oblivious to\slash conscious of, ignorant\slash informed.
\paragraph{``sees'' belief (4 templates, two shown).}
Question: ``Where does Clara think the candle is?''
\begin{enumerate}
\item Clara puts the candle on the chair. Clara [\textit{leaves the workshop. While Clara is away, Jonas moves the candle from the chair to the table. Clara comes back into} $\mid$ \textit{stays in the workshop. Clara sees Jonas move the candle from the chair to the table. Clara is still in}] the workshop.
\item Clara puts the candle on the chair. Clara [\textit{goes outside to take a phone call. While Clara is outside, Jonas moves the candle from the chair to the table. Clara finishes the call and returns.} $\mid$ \textit{takes a phone call without leaving the workshop. During the call, Clara sees Jonas move the candle from the chair to the table. Clara finishes the call.}]
\end{enumerate}
\paragraph{Reworded belief (2 templates, first shown).}
\begin{enumerate}
\item Clara set the candle down on the chair and then [\textit{went out to run an errand. With Clara gone, Jonas picked up the candle and carried it over to the table. Later Clara walked back in.} $\mid$ \textit{sat down nearby. Clara saw Jonas pick up the candle and carry it over to the table. Later Clara stood up.}] Question: ``Where does Clara believe the candle is?''
\end{enumerate}
\paragraph{Photo (4 templates, first shown).}
\begin{enumerate}
\item Clara puts the candle on the chair. [\textit{Clara takes a photo of the whole workshop. After the photo is taken, Jonas moves the candle from the chair to the table.} $\mid$ \textit{Jonas moves the candle from the chair to the table. After the move, Clara takes a photo of the whole workshop.}] The photo is printed and pinned to the wall. Question: ``In the photo, where is the candle?''
\end{enumerate}
\paragraph{Device (4 templates, first shown).}
\begin{enumerate}
\item Clara puts the candle on the chair. A security camera records the whole workshop and [\textit{then switches off. After the camera is off,} $\mid$ \textit{keeps running. While the camera is recording,}] Jonas moves the candle from the chair to the table. The camera's last recording is saved. Question: ``At the end of the camera's last recording, where is the candle?''
\end{enumerate}
\noindent Reality question for every story: ``Where is the candle now?''

\section{Appendix B: Behavior}
\textbf{Model screen.}
Table~\ref{tab:screen} gives accuracy on the representation question for the seven screened models.
Answers were generated freely through a hosted API and parsed for the location; 80 items per model, the same items for every model.

\textbf{Stories used for probing.}
The main text also reports how often Llama and Qwen correctly answer the stories used for probing.
This is measured on the same model weights the probes use, as a forced choice: we start the model's reply with ``On the'' and take the more likely of the two locations as its answer.
On the reality question, both models are correct on every story.

\textbf{Wordings that did not work.}
We first tried belief stories whose two versions differ only in the order of events, as the photo stories do.
Llama-3.3-70B answered all ten such wordings as if the belief were false (0 of 20 correct on the true version), so we switched to contrasts of one word or a short phrase.
Of twenty screened, ten scored 20 of 20 on the true version, and eight of those became the minimal-belief templates.

\section{Appendix C: Transfer at All Positions}
Figure~\ref{fig:positions} shows the curves of Figure~\ref{fig:transfer} at all three token positions, with transfer to device stories and the held-out-template test added.

\textbf{End of story.}
Transfer from minimal belief to photo is at or above 0.95 from layer 31 to 43 in Llama (30 to 40 on the second draw) and settles near 0.8 afterward.
In Qwen it stays below 0.75 through layer 55 and holds at or above 0.91 from layer 57 to 77.
The held-out-template test reaches about 1.00 from layer 8 in Llama and layer 15 in Qwen.

\textbf{Before the representation answer.}
Every transfer shown peaks at 1.00 here, but we draw no conclusion from it.
On the representation question, the correct answer is the initial location in false versions and the final location in true versions, so the probe could be detecting which location the model is preparing to report.

\textbf{Before the reality answer.}
On the reality question the correct answer is the same in both versions, which removes that confound.
Transfer from minimal belief to photo still peaks at 0.99 or above, in a narrower band: around layers 30 to 35 in Llama and 50 to 60 in Qwen.

\textbf{Below-chance transfer in Qwen.}
In Qwen the ``sees'' belief probe falls well below chance on photo stories: to 0.28 around layers 34 to 40 at both answer positions, and to 0.24 around layers 36 to 56 at the end of the story.
An AUROC this far below 0.5 means the probe still separates the two photo versions, but ranks them the wrong way round.

\textbf{Similarity of the two directions.}
The minimal-belief direction and the direction computed from photo stories are far from parallel: at the end of the story their cosine similarity is at most 0.13 in Llama and 0.21 in Qwen over the layers where transfer is high.
This is compatible with the high transfer: the belief direction captures only a small part of how outdated and current photos differ, but that part is enough to separate them.

\section{Appendix D: Logistic-Regression Probes}
The mass-mean direction weights each dimension only by the gap between the two class means.
A logistic-regression probe is fitted to the data, so it can also give more weight to dimensions that separate the classes reliably.
Figure~\ref{fig:logreg} repeats the analysis with it; the pattern is the same but broader.

In Llama, transfer from minimal belief to photo at the end of the story is at or above 0.95 over about layers 29 to 45 and stays between 0.79 and 0.98 afterward.
In Qwen, transfer again appears only late, from about layer 53.
The ``sees'' belief probe transfers better than its mass-mean counterpart in Llama but still peaks at 0.76.
Before the reality answer, transfer from minimal belief to photo stays at or above 0.95 from layer 21 onward in Llama and from layer 42 onward in Qwen.

This probe has 8,192 weights fitted to only 288 training stories, so it can overfit.
For that reason the main text reports the mass-mean direction and uses logistic regression only as a check.

\begin{figure*}[t]
\centering
\includegraphics[width=0.96\textwidth]{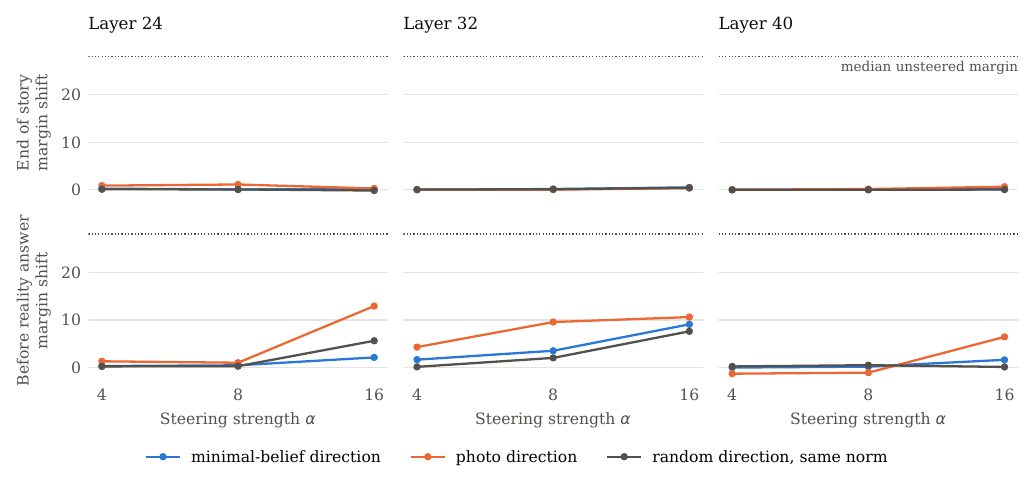}
\caption{Steering on Llama-3.3-70B: mean shift of the log-probability margin toward the pushed answer, over the 192 test stories. Rows give the token where the direction is read. Dotted line: median unsteered margin, shown for scale.}
\label{fig:steer}
\end{figure*}

\section{Appendix E: Steering}
Steering tests whether shifting the model's activations along a probe direction changes its answer.
We ran one such test, on Llama-3.3-70B.

\textbf{Setup.}
A mass-mean direction fitted on the training items is added to the residual stream at a single layer and a single token while the model answers the representation question.
Stories in the false version receive $-\alpha$ times the direction and stories in the true version $+\alpha$ times the direction, so the push is always toward the other answer; $\alpha=1$ is the distance between the two class means.
We tested layers 24, 32 and 40 with $\alpha$ of 4, 8 and 16, at two sites: the direction read at the last story token and added there, and the direction read before the reality answer and added before the representation answer.
The control is a random direction with the norm of the minimal-belief direction.
The test set is 192 held-out stories (32 items; minimal belief, photo and device), of which 190 are answered correctly without steering.

\textbf{Result.}
Almost nothing flips under the belief and photo directions.
Broken down by condition and version, the largest flip rate is 0.10 for the belief and photo directions (3 of 31 minimal true-belief stories) and 0.45 for the random direction.
For scale, the median unsteered margin between the two answers is 28 log-probability units, and the largest mean shift is 12.9 units, at the reality-answer site (Figure~\ref{fig:steer}).

\textbf{Interpretation.}
The test is inconclusive.
Any disruption that lowers the model's confidence also registers as a positive shift, the random direction reaches similar shifts at $\alpha=16$, and we ran no control that pushes in the opposite direction.
The intervention is also weak: it shifts one layer and one token at a time.

\section{Appendix F: Experimental Details}
\textbf{Models.}
\texttt{meta-llama/Llama-3.3-70B-Instruct} and \texttt{Qwen/Qwen2.5-72B-Instruct}, official weights, loaded in bfloat16 across two 80 GB GPUs, with each model's default chat template.
Both have 80 layers and a residual width of 8,192; layer 0 denotes the embeddings.

\textbf{Data.}
Items whose index modulo 5 is below 3 are training items (144) and the rest are test items (96), so a condition has 288 training and 192 test stories.
The two Llama draws use disjoint random fills.

\textbf{Probes.}
Mass-mean probes use the difference of the class means as the direction.
The logistic-regression probes of Appendix D use an L2 penalty ($C=0.1$, fixed before any activations were seen) on features standardized with training-set statistics.
All reported numbers are AUROC on test items, so no decision threshold is involved.
The held-out-template test trains on the training items of all but one template of a condition and tests on the test items of the remaining template, averaged over templates.

\textbf{Compute.}
One extraction run takes about 25 minutes; fitting all probes takes under two minutes on 32 CPU cores.

\section{Appendix G: Further Limitations}
We report no probing results for models below 70B parameters.
Each run fills the templates with a random draw of names, objects and places. Qwen was run on one draw; Llama was run on two, which use the same templates, so they test robustness to the fills but not to the story wording.
We report no confidence intervals, threshold accuracies or probe-score distributions.

\end{document}